\documentclass[10pt,twocolumn,letterpaper]{article}
\usepackage[pagenumbers]{cvpr}
\usepackage[T1]{fontenc}
\usepackage{multirow}
\usepackage{microtype}
\newcommand{\best}[1]{\textbf{#1}}
\newcommand{\second}[1]{\underline{#1}}
\definecolor{cvprblue}{rgb}{0.21,0.49,0.74}
\usepackage[pagebackref,breaklinks,colorlinks,allcolors=cvprblue]{hyperref}
\def\confName{CVPR}
\def\confYear{2027}
\title{Clinical Prompt-Guided Region-Adaptive Low-quality Fundus Image Enhancement with Uncertainty-Aware Fusion}
\author{Qingshan Hou$^{1}$ \quad Yangyang Liu$^{2,3,*}$ \quad Fan Wu$^{1}$ \quad Min Xue$^{1}$\\
Xuhui Huang$^{1,*}$ \quad Meng Wang$^{4}$ \quad Peng Cao$^{5}$ \quad Huazhu Fu$^{6}$\\[0.5em]
{\small $^{1}$ Taiyuan University of Technology, China}\\
{\small $^{2}$ Jiangsu Second Normal University, China}\\
{\small $^{3}$ Nanjing University, China}\\
{\small $^{4}$ National University of Singapore, Singapore}\\
{\small $^{5}$ Northeastern University, China}\\
{\small $^{6}$ Agency for Science, Technology and Research (A*STAR), Singapore}\\[0.35em]
{\small E-mail: \href{mailto:houqingshancv@gmail.com}{\nolinkurl{houqingshancv@gmail.com}},
\href{mailto:liuyy@jssnu.edu.cn}{\nolinkurl{liuyy@jssnu.edu.cn}},
\href{mailto:huangxuhui@tyut.edu.cn}{\nolinkurl{huangxuhui@tyut.edu.cn}}}}
\begin{document}
\maketitle
\begin{abstract}
Fundus image enhancement plays a fundamental role in reliable computer-aided ophthalmic diagnosis, yet existing methods typically apply a uniform enhancement strategy to the entire image, overlooking the distinct restoration requirements of retinal structure, pathological lesions, and degraded background regions. We propose \emph{CLinically Aware Region-adaptive Enhancement (CLARE)}, a unified framework that explicitly models these complementary clinical priors through triple dedicated prompts describing retinal structures, pathological lesions, and image degradation. To bridge general vision-language knowledge with fundus-specific semantics, CLARE introduces a Clinical Prompt Adapter (CPA) that adapts a pretrained vision-language encoder to learn clinically discriminative prompt representations. These prompt representations are integrated with visual features through cross-modal attention and translated into region-specific enhancement via prompt-conditioned spatial modulation, producing complementary enhancement maps under different clinical priors. To effectively combine these branch predictions while reducing fusion artifacts, CLARE further incorporates enhancement map consistency regularization and uncertainty-aware hard-region supervision to generate the final enhanced image. Extensive experiments on two public fundus benchmarks demonstrate that CLARE consistently achieves state-of-the-art performance in both image enhancement quality and downstream diabetic retinopathy grading, highlighting the effectiveness of explicitly modeling complementary clinical priors for clinically faithful fundus image enhancement.
\end{abstract}

\section{Introduction}
\begin{figure}[t]
\centering
\includegraphics[width=\linewidth]{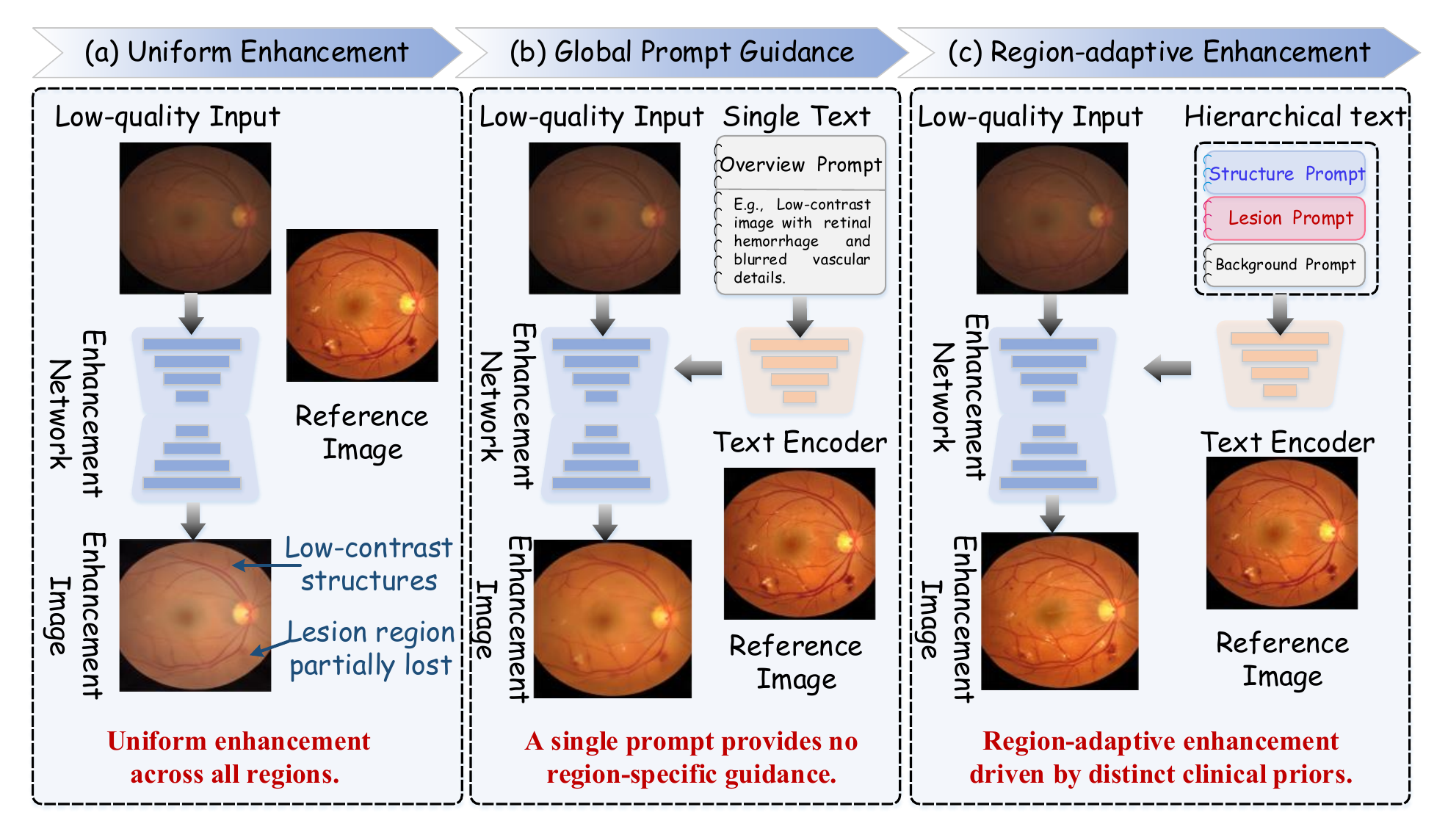}
\caption{Motivation for region-adaptive fundus enhancement.(a) Uniform enhancement ignores regional differences, leading to structural blur and lesion detail loss. (b) A single global prompt provides identical guidance for all regions. (c) CLARE uses Structure, Lesion, and Background prompts for region-specific enhancement with clinical guidance.}
\label{fig:motiv}
\end{figure}

Fundus imaging offers a low-cost and non-invasive approach for screening retinal diseases~\cite{sivaprasad2026advances}, where image quality plays a critical role in reliable clinical assessment and automated analysis. However, images captured in uncontrolled settings often suffer from uneven illumination, blur, and low contrast, which hinder clinical assessment and automated analysis~\cite{hou2024collaborative,li2025fundus}.
As shown in Figure~\ref{fig:motiv}(a), existing enhancement methods, including Retinex-based approaches~\cite{li2022complexity,hussein2019retinex}, frequency-domain methods~\cite{leefrequency,ren2026hgnet}, and GAN-based models~\cite{cheng2021secret,zhao2026unsupervised}, typically apply the same enhancement strategy across the entire image. Such uniform processing may overlooks the distinct characteristics of retinal structures, lesions, and degraded background regions, leading to incomplete detail recovery or unrealistic artifacts~\cite{li2023generic,veena2025analysis}.

As illustrated in Figure~\ref{fig:motiv}(b), recent low-level vision methods have explored natural language or learnable prompts to provide global guidance for image enhancement~\cite{potlapalli2023promptir,luo2024controlling}. However, these methods typically treat the input image as a unified entity and lack explicit guidance for clinically distinct regions, such as retinal structures, lesions, and degraded background regions, limiting their ability to provide region-specific enhancement. Meanwhile, fundus enhancement methods have begun to incorporate region-aware designs. For example, a recent multi-scale target-aware framework addresses boundary preservation and artifact reduction by introducing target-specific features~\cite{wu2026multi}, highlighting the importance of region-aware enhancement. However, existing methods mainly achieve region awareness through architectural designs, without explicit clinical interpretable guidance or effective use of prior knowledge from vision-language models.

Motivated by this gap, we propose CLARE, a clinically aware region-adaptive enhancement framework that introduces triple complementary clinical prompts, namely Structure, Lesion, and Background, to guide region-specific enhancement through different clinical prompt adapters. As illustrated in Figure~\ref{fig:motiv}(c), unlike previous text-guided enhancement methods that rely on a single global prompt, CLARE generates three prompt-guided enhancement predictions and adaptively fuses them at the pixel level, allowing each region to receive the most relevant clinical guidance. To balance branch specialization and global consistency, we further introduce an uncertainty-aware supervision strategy based on Jensen–Shannon divergence between branch predictions, focusing additional supervision on clinically ambiguous regions where different priors provide complementary information.
Our main contributions are as follows:

\noindent$\bullet$ We propose a clinically aware region-adaptive enhancement framework that moves beyond uniform image-level processing by leveraging structure, lesion, and background prompts to capture the enhancement requirements of distinct retinal regions.

\noindent$\bullet$ To learn discriminative promopt representations, we propose a dual-level semantic regularization scheme combining instance-level contrastive learning with prototype-level semantic anchoring for cross-modal alignment.

\noindent$\bullet$ Propose an uncertainty-aware collaborative enhancement strategy integrates branch consistency regularization and hard-region supervision to improve enhancement fidelity while suppressing local fusion artifacts.

\section{Related Works}
Classical fundus enhancement methods typically rely on Retinex decomposition~\cite{li2022complexity} or frequency-domain processing~\cite{leefrequency} to adjust illumination and contrast, but these approaches mainly model low-level pixel statistics without anatomical or pathological awareness. With the development of deep learning, GAN-based methods have been introduced to learn mappings from low-quality to high-quality fundus images~\cite{hou2024reference}. However, recent studies have shown that frequency-based methods may struggle to recover lesion boundaries consistently, while GAN-based methods may hallucinate unrealistic pathological features that increase misdiagnosis risk~\cite{guo2024multi,wu2023fundus}. More importantly, existing methods generally apply the same enhancement strategy across the entire image, overlooking the fact that different retinal regions have distinct visual characteristics and clinical requirements, recent studies have explored region-aware enhancement strategies: a multi-scale target-aware framework aggregates information from different scales to alleviate boundary inconsistency and artifact generation~\cite{wu2026multi}, and a comprehensive review of fundus image quality assessment and enhancement highlights region- and lesion-aware processing as an important research direction~\cite{li2025fundus}. Nevertheless, these methods achieve region awareness implicitly through network design, making it difficult to provide explicit and interpretable guidance for different retinal regions. Furthermore, they do not fully utilize the rich semantic knowledge encoded in pretrained vision-language models.

A parallel line of research has explored prompt-based image restoration. PromptIR learns input-dependent degradation prompts and injects them through a Prompt Interaction Module for all-in-one image restoration~\cite{potlapalli2023promptir}. DA-CLIP adapts a frozen CLIP encoder with a lightweight controller to align image content and degradation features with text prompts across multiple degradation types~\cite{luo2024controlling}. Other methods leverage image-aware prompt pairs for lookup-table-based image enhancement~\cite{chen2023clip}, or learn positive and negative CLIP prompts to estimate illumination in backlit scenes~\cite{gaintseva2024rave}. Although these methods demonstrate the effectiveness of prompts in capturing global degradation characteristics with minimal additional parameters, they rely on image-level guidance and overlook the heterogeneous enhancement requirements of different retinal regions. As a result, they cannot explicitly model the distinct enhancement needs of anatomical structures, pathological lesions, and background areas, nor resolve the conflicts among these region-specific objectives, which are essential for fundus image enhancement.

\begin{figure*}[t]
\centering
\includegraphics[width=0.9\textwidth]{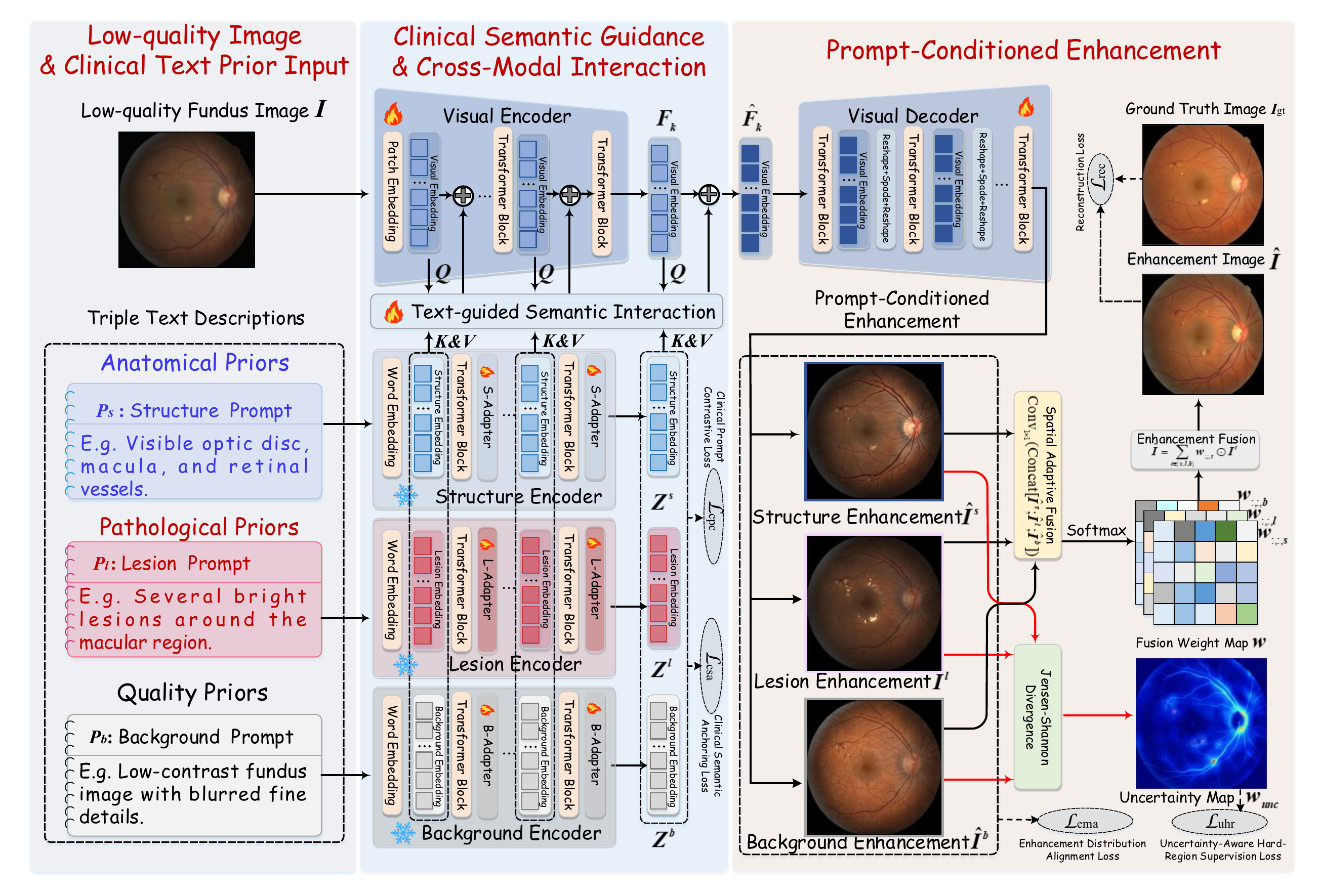}
\caption{Overview of the CLARE framework.
CLARE takes a low-quality fundus image $\boldsymbol{I}$ and three clinical text prompts $\boldsymbol{\{P_s; P_l; P_b\}}$ as inputs.
Each prompt is encoded by a dedicated adapter (S/L/B-Adapter) within the related text encoders, producing prompt-specific embeddings $\boldsymbol{\{Z^s,Z^l, Z^b\}}$.
These embeddings interact with visual features $\boldsymbol{F_k}$ via cross-modal attention to yield clinically-attended features $\boldsymbol{\tilde{F}_k}$, which are decoded by a SPADE-based decoder~\cite{park2019semantic} into three prompt-conditioned enhancement maps $\boldsymbol{\hat{I}^s, \hat{I}^l, \hat{I}^b}$. A Spatial Adaptive Fusion module combines them into the final output $\hat{\boldsymbol{I}}$.}
\label{Overview}
\end{figure*}

\section{Method}
\label{sec:model}

In this section, we present clinically aware region-adaptive enhancement method. As illustrated in Figure~\ref{Overview}, CLARE takes a low-quality fundus image and three clinical prompts as inputs to generate an enhanced image. The prompts are encoded into adaptive embeddings and integrated with multi-scale visual features to provide region-specific guidance. Guided by different prompts, the network learns complementary enhancement representations and adaptively fuses them to recover retinal structures, lesion details, and degraded background regions.

\subsection{Clinical Text Prompt Formulation}
The triple clinical prompts are constructed from available clinical annotations and image quality attributes using predefined templates, and further refined into natural language descriptions with the assistance of a large language model.

\noindent\textbf{Structure Prompt ($\boldsymbol{P_s}$).}
The structure prompt describes retinal anatomical information, such as the optic disc, macula, and retinal vessels. By introducing structural priors, it guides the enhancement process to preserve anatomical morphology, vessel continuity, and spatial consistency.

\noindent\textbf{Lesion Prompt ($\boldsymbol{P_l}$).}
The lesion prompt characterizes pathological patterns, including lesion presence, distribution, and categories. It provides lesion-aware guidance to maintain subtle diagnostic details, preserve pathological fidelity, and reduce the risk of introducing unrealistic structures.

\noindent\textbf{Background Prompt ($\boldsymbol{P_b}$).}
The background prompt encodes image degradation characteristics, including uneven illumination, blur, low contrast, and imaging artifacts. It provides degradation-aware priors that selectively enhance low-quality regions while preventing over-enhancement of well-preserved regions.

\subsection{Clinical Semantic Guidance}
\label{sec}
Although the pretrained text encoder provides rich vision-language knowledge, its representations are not specialized for fundus-specific clinical semantics. Directly encoding clinical prompts cannot adequately distinguish anatomical, pathological, and degradation-related information. To bridge this domain gap, we propose a clinical prompt adapter (CPA), which performs prompt-specific semantic adaptation through lightweight adapters while preserving the general language knowledge of the pretrained encoder.

Instead of a shared adapter for all prompts, CPA employs independent branches for structure, lesion, and background semantics. Since retinal structure provides the structural basis for lesion localization and image degradation, we introduce a hierarchical initialization strategy: the S-Adapter is first optimized to capture structure-aware representations, whose parameters then initialize the L-Adapter and B-Adapter.
Each adapter adopts a lightweight bottleneck (down-projection, GELU activation, up-projection) followed by a Multi-Head Self-Attention (MHSA) module for contextual semantic modeling.
Given prompt embeddings $\boldsymbol{Z}^{t}_{0}\in\mathbb{R}^{L\times d}$ with $t\in{s,l,b}$, the refined prompt representation follows:
\begin{equation}
\boldsymbol{Z}^t = \mathrm{MHSA}\!\Big(\boldsymbol{W}^{t}_{\mathrm{up}}\, \mathrm{GELU}\!\big(\boldsymbol{Z}^t_0 \boldsymbol{W}^{t}_{\mathrm{down}}\big)\Big) + \boldsymbol{Z}^t_0
\end{equation}
where $\boldsymbol{W}^{t}_{\mathrm{down}}\in\mathbb{R}^{d\times r}$ and $\boldsymbol{W}^{t}_{\mathrm{up}}\in\mathbb{R}^{r\times d}$ with $r\ll d$.
The resulting embeddings $\{\boldsymbol{Z}^{s},\boldsymbol{Z}^{l},\boldsymbol{Z}^{b}\}$ are used for cross-modal interaction with visual features, and are further regularized by two semantic losses to improve their discriminability and consistency: an instance-level Clinical Prompt Contrastive Loss ($\mathcal{L}_{\mathrm{cpc}}$) and a prototype-level Clinical Semantic Anchoring Loss ($\mathcal{L}_{\mathrm{csa}}$).

\paragraph{Clinical Prompt Contrastive Loss $\mathcal{L}_{\mathrm{cpc}}$.}
The contrastive loss encourages prompt embeddings of the same semantic type to remain close while separating different prompt types. For each prompt embedding $\boldsymbol{Z}_i^t$, positive samples $\mathcal{P}^{+}(i,t)=\{\boldsymbol{Z}^{t}_{j}\mid j\neq i\}$ are embeddings of the same prompt type from other training images, whereas negative samples $\mathcal{P}^{-}(i,t)=\{\boldsymbol{Z}^{t'}_{i}\mid t'\neq t\}$ correspond to different prompt types within the same image. The loss is formulated as:
\begin{gather}
\begin{aligned}
&\mathcal{L}_{\mathrm{cpc}}
=-\sum_{i}\sum_{t\in\{s,l,b\}}\frac{1}{|\mathcal P^{+}(i,t)|}
\sum_{\boldsymbol Z^{+}\in\mathcal P^{+}(i,t)}\\
&\log\frac{\exp(\langle\boldsymbol Z_i^t,\boldsymbol Z^{+}\rangle/\tau)}{
\exp(\langle\boldsymbol Z_i^t,\boldsymbol Z^{+}\rangle/\tau)
+\sum_{\boldsymbol Z^{-}\in\mathcal P^{-}(i,t)}\exp(\langle\boldsymbol Z_i^t,\boldsymbol Z^{-}\rangle/\tau)}
\end{aligned}
\raisetag{34pt}
\label{eq:cpc}
\end{gather}
where $\langle\cdot,\cdot\rangle$ denotes cosine similarity and $\tau$ is the temperature parameter.

\paragraph{Clinical Semantic Anchoring Loss $\mathcal{L}_{\mathrm{csa}}$.}

While $\mathcal{L}_{\mathrm{cpc}}$ improves instance-level discrimination, it does not explicitly preserve category-level semantic identities. We therefore introduce a prototype-based anchoring loss, where each prompt embedding is aligned with its corresponding clinical prototype while being separated from prototypes of other prompt categories.
Each prototype $\mathbf{p}_t$ is updated as the exponential moving average (EMA) of prompt embeddings $\{\boldsymbol{Z}_i^t\}$ with detached gradients.
This constraint is implemented using the following soft hinge loss:
\begingroup
\thinmuskip=1mu
\medmuskip=2mu
\thickmuskip=2mu
\begin{equation}
\mathcal{L}_{\mathrm{csa}}
=\sum_i\sum_t\max\!\Bigl(0,\;m
+\max_{t'\neq t}\langle\boldsymbol Z_i^t,\mathbf p_{t'}\rangle
-\langle\boldsymbol Z_i^t,\mathbf p_t\rangle\Bigr)
\label{eq:csa}
\end{equation}
\endgroup

$\mathcal{L}_{\mathrm{csa}}$ encourages $\{\boldsymbol{Z}_i^t\}$ to form compact clusters around their corresponding clinical prototypes. Together, $\mathcal{L}_{\mathrm{cpc}}$ and $\mathcal{L}_{\mathrm{csa}}$ enforce instance-level discrimination and category-level consistency for subsequent cross-modal interaction.

\subsection{Prompt-Conditioned Enhancement}
\label{sec:decoder}

To condition visual representations on clinical semantics, we employ cross-modal attention followed by spatially adaptive decoding. The prompt embeddings are concatenated into a shared key-value sequence $\boldsymbol{Z}_{\mathrm{kv}}=[\boldsymbol{Z}^{s};\boldsymbol{Z}^{l};\boldsymbol{Z}^{b}]\in\mathbb{R}^{N\times d}$. For the $k$-th encoder feature map $\boldsymbol{F}_k\in\mathbb{R}^{H_k\times W_k\times C}$, visual features serve as queries, while prompt embeddings provide keys and values. Cross-modal attention is formulated as:
\begin{equation}
\tilde{\boldsymbol{F}}_k=\mathrm{softmax}\left(\frac{\boldsymbol{Q}_k\boldsymbol{K}^{\top}}{\sqrt d}\right)\boldsymbol{V}+\boldsymbol{F}_k
\label{eq:crossattn}
\end{equation}
where$\boldsymbol{Q}_k=\boldsymbol{F}_k\boldsymbol{W}_Q,\boldsymbol{K}=\boldsymbol{Z}_{\boldsymbol{kv}}\boldsymbol{W}_K,\boldsymbol{V}=\boldsymbol{Z}_{\boldsymbol{kv}}\boldsymbol{W}_V$.

The clinically-aware features $\tilde{\boldsymbol{F}}_k$ are progressively decoded via Spatially Adaptive Denormalization (SPADE), which performs prompt-conditioned spatial modulation throughout decoding, since uniform decoding cannot capture the heterogeneous restoration needs of different retinal regions.
At decoder layer $\ell$, let$\tilde{\boldsymbol{F}}^\ell\in\mathbb{R}^{H^\ell\times W^\ell\times C}$ denote the intermediate feature map. The modulation parameters are generated as $\boldsymbol{\gamma}^{\ell}=\mathrm{Conv}_{1\times1}(\tilde{\boldsymbol{F}}^\ell),\boldsymbol{\beta}^{\ell}=\mathrm{Conv}_{1\times1}(\tilde{\boldsymbol{F}}^\ell)$, and are used to modulate the normalized feature according to:
\begin{equation}
\hat{\boldsymbol{F}}^\ell=\boldsymbol{\gamma}^{\ell}\odot\frac{\tilde{\boldsymbol{F}}^\ell-\boldsymbol{\mu}^{\ell}}{\boldsymbol{\sigma}^{\ell}}+\boldsymbol{\beta}^{\ell}
\label{eq:spade}
\end{equation}
where $\boldsymbol{\mu}^{\ell}$ and $\boldsymbol{\sigma}^{\ell}$ denote the channel-wise mean and standard deviation, respectively.
This design enables simultaneous preservation of anatomical structures, lesion fidelity, and degraded background enhancement.

The three branches capture complementary information under different clinical priors but should remain globally consistent, while localized discrepancies in clinically ambiguous regions reflect complementary evidence. We therefore introduce an Enhancement Map Alignment loss $\mathcal{L}_{\mathrm{ema}}$ for global consistency and an Uncertainty-aware Hard-region supervision loss $\mathcal{L}_{\mathrm{uhr}}$ for local ambiguity, before fusing the branch predictions into the final enhanced image.

\paragraph{Enhancement Map Alignment Loss $\mathcal{L}_{\mathrm{ema}}$.}
Although each branch focuses on a different clinical prior, their predictions should remain globally consistent while allowing localized differences that reflect prompt-specific enhancement characteristics. Otherwise, inconsistent branch predictions may degrade the subsequent adaptive fusion.
To encourage global consistency, we first normalize each branch prediction into a pixel-wise RGB probability distribution
$\hat{\mathbf p}^{t}\in\Delta^{3-1}$ using a channel-wise softmax.
The discrepancy between different branch predictions is measured by the symmetric Kullback-Leibler (KL) divergence and the alignment loss is defined as:
\begin{equation}
D(t,t')=\frac{1}{2}\left[\mathrm{KL}\left(\hat{\mathbf p}^{t}\middle\|\hat{\mathbf p}^{t'}\right)+\mathrm{KL}\left(\hat{\mathbf p}^{t'}\middle\|\hat{\mathbf p}^{t}\right)\right]
\label{eq:kl_sym}
\end{equation}

\begin{equation}
\begin{aligned}
\mathcal{L}_{\mathrm{ema}}
=\frac{1}{3}\sum_{(t,t')\in\mathcal T}D(t,t'),
\mathcal T=\{({s,l}),({s,b}),({l,b})\}
\end{aligned}
\label{eq:ema}
\end{equation}
which encourages consistent enhancement across branches while preserving their complementary characteristics.

\paragraph{Uncertainty-aware Hard-region Supervision Loss $\mathcal{L}_{\mathrm{uhr}}$.}
Even after enforcing global consistency, localized disagreement naturally remains in clinically challenging regions. Such disagreement reflects uncertainty regarding the most appropriate enhancement strategy and therefore provides a useful cue for identifying hard regions. We estimate pixel-wise uncertainty using the Jensen--Shannon Divergence (JSD) among the three branch predictions:
\begin{equation}
  \mathbf{w}_{\mathrm{unc}}(x,y) = \mathrm{JSD} \bigl(     \hat{p}^{\mathrm{s}}_{xy},  \hat{p}^{\mathrm{l}}_{xy},  \hat{p}^{\mathrm{b}}_{xy}\bigr)\in [0,\ln3]
  \label{eq:jsd}
\end{equation}
where $\hat p^{t}_{xy}$ denotes the RGB distribution at pixel $(x,y)$ for prompt type $t$. Higher JSD values indicate larger disagreement and thus higher reconstruction uncertainty. The uncertainty map is used to weight an auxiliary branch-wise reconstruction loss:
\begin{equation}
  \mathcal{L}_{\mathrm{uhr}} = \sum_{x,y} \mathbf{w}_{\mathrm{unc}}(x,y) \frac{1}{3} \sum_{t\in\{\mathrm{s,l,b}\}}\left\|\hat{\mathbf I}^{t}_{xy} - (\mathbf I_{\mathrm{gt}})_{xy}\right\|_1
  \label{eq:uhr}
\end{equation}
thereby focusing supervision on clinically ambiguous regions while avoiding unnecessary optimization of already well-enhancement regions.

After branch collaboration has been established through global alignment and uncertainty-aware supervision, the three branch predictions are adaptively fused to produce the final enhanced image. Specifically, a spatial adaptive fusion module predicts pixel-wise fusion weights by applying a $1\times1$ convolution followed by a channel-wise softmax,
$\boldsymbol W=\mathrm{softmax}\!\left(\boldsymbol{Conv}_{1\times1}\!\left([\hat{\boldsymbol I}^{\boldsymbol s};\hat{\boldsymbol I}^{\boldsymbol l};\hat{\boldsymbol I}^{\boldsymbol b}]\right)\right)\in\mathbb R^{H\times W\times3}$, and the final prediction is obtained as:
\begin{equation}
\hat{\boldsymbol I}=\sum_{t\in\{ s, l, b\}}\boldsymbol W^{t}\odot\hat{\boldsymbol I}^{t}
\end{equation}
where $\boldsymbol W^{t}\in\mathbb R^{H\times W}$ denotes the spatial weight map for prompt type $t$, satisfying $\sum_t\mathbf W^t=\mathbf1$ at each pixel.
This adaptive fusion allows each spatial location to be reconstructed primarily from the most reliable clinical prior, enabling anatomical regions, lesion regions, and degraded backgrounds to benefit from their corresponding prompt-specific enhancement.
The overall training objective is:
\begin{equation}
\begin{aligned}
\mathcal L_{\mathrm{total}}={}&\mathcal L_{\mathrm{rec}}+\lambda_1\mathcal L_{\mathrm{cpc}}+\lambda_2\mathcal L_{\mathrm{csa}}\\
&+\lambda_3\mathcal L_{\mathrm{ema}}+\lambda_4\mathcal L_{\mathrm{uhr}}
\end{aligned}
\label{eq:total}
\end{equation}
where $\mathcal L_{\mathrm{rec}}$ denotes the $\ell_1$ reconstruction loss between the final enhanced image $\hat{\boldsymbol I}$ and the ground-truth image $\boldsymbol I_{\mathrm{gt}}$, and $\lambda_1$-$\lambda_4$ are balancing coefficients.

\begin{table*}[t]
\centering
\caption{Comparison across all four evaluation perspectives on the EyeQ test set. Best in \textbf{bold}, second-best \underline{underlined}.}
\label{tab:sota-synthetic}
\setlength{\tabcolsep}{3pt}
\resizebox{0.8\textwidth}{!}{
\begin{tabular}{lccc ccc cc cc}
\toprule

& \multicolumn{3}{c}{Image Quality} & \multicolumn{3}{c}{Perceptual Fidelity} & \multicolumn{2}{c}{\shortstack{Downstream Clinical Utility}} & \multicolumn{2}{c}{\shortstack{Clinical Readability}} \\
\cmidrule(lr){2-4}\cmidrule(lr){5-7}\cmidrule(lr){8-9}\cmidrule(lr){10-11}

\multirow{-2}{*}{Method} & PSNR$\uparrow$ & SSIM$\uparrow$ & LPIPS$\downarrow$ & NIQE$\downarrow$ & BRISQUE$\downarrow$ & MUSIQ$\uparrow$ & Accuracy$\uparrow$ & QWK$\uparrow$ & Likert$\uparrow$ & ICC \\
\midrule
He et al.~\cite{he2010single}     & 15.56 & 0.759 & 0.415 & 8.42 & 54.8 & 27.9 & 59.8 & 0.487 & 1.4 & 0.61 \\
LIME~\cite{guo2016lime}             & 13.54 & 0.868 & 0.398 & 8.05 & 52.1 & 29.6 & 61.2 & 0.502 & 1.6 & 0.63 \\
\midrule
SAT-Net~\cite{wen2025sat}                     & 25.10 & 0.855 & 0.168 & 5.21 & 33.6 & 47.3 & 71.4 & 0.652 & 2.6 & 0.73 \\
Diff-Retinex++~\cite{yi2025diff}    & 26.03 & 0.840 & 0.159 & 4.96 & 31.8 & 49.5 & 72.6 & 0.664 & 2.8 & 0.74 \\
I-SECRET~\cite{cheng2021secret}     & 27.36 & 0.908 & 0.131 & 4.35 & 27.2 & 54.6 & 75.9 & 0.701 & 3.2 & 0.77 \\
RFormer~\cite{deng2022rformer}      & 24.37 & 0.862 & 0.174 & 5.38 & 34.9 & 46.1 & 71.0 & 0.648 & 2.6 & 0.73 \\
SCR-Net~\cite{li2022structure}      & 26.37 & 0.876 & 0.148 & 4.72 & 29.9 & 51.2 & 73.8 & 0.679 & 2.9 & 0.75 \\
PCE-Net~\cite{liu2022degradation}   & 22.44 & 0.872 & 0.191 & 5.74 & 37.5 & 43.8 & 69.5 & 0.631 & 2.4 & 0.72 \\
MTRL-FIE~\cite{wu2026multi}                   & 28.20 & 0.915 & 0.118 & 4.02 & 24.8 & 57.3 & 77.6 & 0.719 & 3.4 & 0.78 \\
\midrule
PromptIR~\cite{potlapalli2023promptir}        & 27.65 & 0.905 & 0.126 & 4.21 & 26.3 & 55.8 & 76.5 & 0.708 & 3.3 & 0.78 \\
Rave~\cite{gaintseva2024rave}                 & 26.80 & 0.895 & 0.142 & 4.58 & 28.6 & 52.9 & 74.7 & 0.688 & 3.0 & 0.76 \\
DA-CLIP~\cite{luo2024controlling}             & \second{28.55} & \second{0.918} & \second{0.109} & \second{3.84} & \second{23.5} & \second{58.9} & \second{78.9} & \second{0.734} & \second{3.6} & \second{0.79} \\
\midrule
\textbf{CLARE (Ours)} & \shortstack{\best{30.90}\best{(+2.35)}} & \shortstack{\best{0.941}\best{(+0.023)}} & \shortstack{\best{0.061}\best{($-$0.048)}} & \shortstack{\best{3.02}\best{($-$0.82)}} & \shortstack{\best{16.4}\best{($-$7.1)}} & \shortstack{\best{65.7}\best{(+6.8)}} & \shortstack{\best{84.6}\best{(+5.7)}} & \shortstack{\best{0.802}\best{(+0.068)}} & \shortstack{\best{4.3}\best{(+0.7)}} & \shortstack{\best{0.85}\best{(+0.06)}} \\
\bottomrule
\end{tabular}}

\end{table*}

\section{Experiments}

\subsection{Datasets}
We evaluate CLARE on two public fundus image datasets, EyeQ~\cite{fu2019evaluation} and DeepDRiD~\cite{LIU2022100512}. EyeQ contains 28,792 fundus images with three quality levels (Good, Usable, and Reject). Following the official split, the 8,347 Good-quality training images are used as high-quality references for degradation synthesis and model training, while the Usable and Reject subsets from the test set are adopted as an unpaired real-world benchmark. DeepDRiD, containing 2,000 fundus images with image quality annotations and diabetic retinopathy severity grades (0-4), is further used for cross-dataset generalization evaluation. Following previous degradation simulation strategies~\cite{shen2020modeling,li2023generic}, paired low-quality images are synthesized from EyeQ by modeling four common degradation factors, including uneven illumination, blur, low contrast, and imaging artifacts. Each degradation is generated with three severity levels, and the synthesized dataset is split into training, validation, and testing sets with an 8:1:1 ratio. For each image, three clinical prompts are constructed from clinical annotations and image quality information to provide complementary guidance on retinal structures, pathological lesions, and degradation characteristics.

\subsection{Implementation Details and Evaluation Metrics}

The text prompts are encoded using a frozen BiomedCLIP text encoder. The CPA modules use a bottleneck dimension of $r=64$ with an embedding dimension of $d=512$, and each adapter branch adopts a 4-head MHSA module. The visual encoder and enhancement decoder are implemented with a 4-stage Vision Transformer backbone.
The model is trained with a three-stage curriculum strategy for 85 epochs. The first stage optimizes the structure branch with structure-related prompts, the second introduces lesion-aware adaptation, and the third jointly optimizes all branches with degradation-aware guidance and uncertainty supervision. The model is trained using AdamW with an initial learning rate of $2\times10^{-4}$ and cosine decay scheduling. The batch size is set to 16, and training is performed on 8 NVIDIA 5090 GPUs. The loss weights are set to $\{\lambda_1,\lambda_2,\lambda_3,\lambda_4\}=\{0.1,0.1,0.05,0.2\}$.

We evaluate CLARE from four aspects: image quality, perceptual similarity, clinical utility, and uncertainty reliability. On the paired synthetic test set, PSNR~\cite{hore2010image}, SSIM~\cite{wang2004image}, and LPIPS~\cite{zhang2018unreasonable} are used for full-reference evaluation, while NIQE~\cite{mittal2012making}, BRISQUE~\cite{mittal2012no}, and MUSIQ~\cite{ke2021musiq} are adopted for no-reference assessment. Clinical effectiveness is further evaluated through diabetic retinopathy (DR) grading performance using Quadratic Weighted Kappa (QWK)~\cite{gulshan2016development, cohen1968weighted}. Three ophthalmologists additionally assess clinical readability using a 5-point Likert scale, with inter-rater reliability measured by the intraclass correlation coefficient (ICC)~\cite{fleiss1979intraclass, kottner2011guidelines}.

\begin{figure*}[t]
\centering
\includegraphics[width=0.9\textwidth]{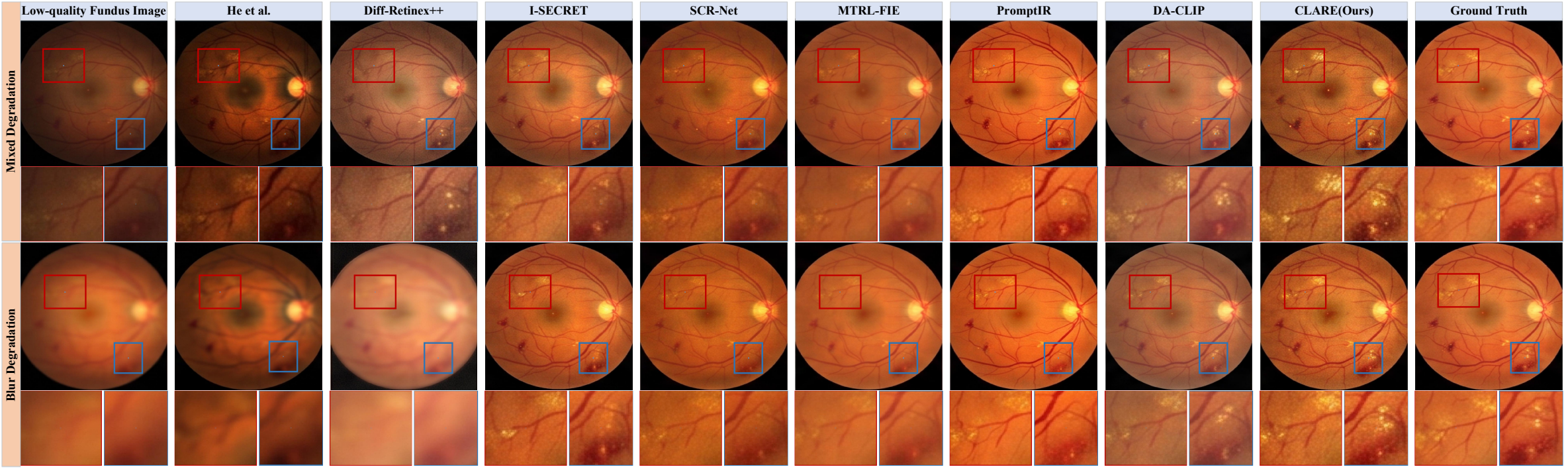}
\caption{Qualitative comparison under mixed degradation (top) and blur degradation (bottom).}
\label{fig:qualitative}
\end{figure*}
\subsection{Comparison with State-of-the-Art Methods}
We compare CLARE with 12 representative methods from three categories: (i) classical enhancement methods: LIME~\cite{guo2016lime} and He et al.~\cite{he2010single}; (ii) recent fundus image enhancement methods: Diff-Retinex++~\cite{yi2025diff}, MTRL-FIE~\cite{wu2026multi}, SAT-Net~\cite{wen2025sat}, PCE-Net~\cite{liu2022degradation}, SCR-Net~\cite{li2022structure}, RFormer~\cite{deng2022rformer}, and I-SECRET~\cite{cheng2021secret}; and (iii) text-guided enhancement methods: Rave~\cite{gaintseva2024rave}, PromptIR~\cite{potlapalli2023promptir}, and DA-CLIP~\cite{luo2024controlling}. Table~\ref{tab:sota-synthetic} summarizes the results from four evaluation perspectives.

The three categories show clear trends. Classical methods perform worst (13.54-15.56 dB) since natural-image priors are unsuitable for fundus images and often introduce artifacts. Fundus-specific methods improve results (22.44-28.20 dB) via generic restoration priors but do not explicitly model the distinct needs of structures, lesions, and backgrounds, often over-smoothing vessels or missing lesions. Text-guided methods provide the strongest baselines (26.80-28.55 dB), highlighting the benefits of incorporating semantic prompts, but their image-level guidance still lacks region specificity. By combining clinical prompts with region-specific supervision, CLARE outperforms DA-CLIP by 2.35 dB in PSNR and shows even larger gains in downstream accuracy (+5.7) and Likert readability (+0.7), indicating better preservation of clinically important details.

\begin{table}[t]
\centering
\caption{PSNR (dB) for different degradation types on the EyeQ test set. Representative methods from each category are included for comparison.}
\label{tab:degradation-breakdown}
\setlength{\tabcolsep}{3pt}
\resizebox{\linewidth}{!}{
\begin{tabular}{lccccc}
\toprule
Degradation Type & LIME & Diff-Retinex++ & MTRL-FIE & DA-CLIP & \textbf{CLARE} \\
\midrule
Illumination            & 14.2 & 26.8 & 28.9 & 29.3 & \best{31.8} \\
Blur                     & 13.8 & 25.6 & 27.7 & 28.1 & \best{30.4} \\
Low contrast             & 14.6 & 26.4 & 28.5 & 28.9 & \best{31.2} \\
Mixed        & 11.9 & 24.1 & 26.3 & 26.8 & \best{29.6} \\
\bottomrule
\end{tabular}
}

\end{table}
Table~\ref{tab:degradation-breakdown} reports PSNR per degradation type. All methods follow a similar trend, with mixed degradation being the most challenging, and CLARE shows its largest gain over DA-CLIP there (+2.8 dB) versus smaller gaps for single degradations, demonstrating the benefit of region-specific enhancement when multiple degradations co-occur.

\begin{table*}[t]
\centering
\caption{Zero-shot cross-dataset generalization from EyeQ synthetic training pairs to DeepDRiD.}
\label{tab:cross-dataset}
\setlength{\tabcolsep}{3pt}
\resizebox{0.8\textwidth}{!}{
\begin{tabular}{lccc ccc cc cc}
\toprule
 & \multicolumn{3}{c}{Image Quality} & \multicolumn{3}{c}{Perceptual Fidelity} & \multicolumn{2}{c}{\shortstack{Downstream Clinical Utility}} & \multicolumn{2}{c}{\shortstack{Clinical Readability}} \\
\cmidrule(lr){2-4}\cmidrule(lr){5-7}\cmidrule(lr){8-9}\cmidrule(lr){10-11}
\multirow{-2}{*}{Method}
& PSNR$\uparrow$ & SSIM$\uparrow$ & LPIPS$\downarrow$
& NIQE$\downarrow$ & BRISQUE$\downarrow$ & MUSIQ$\uparrow$
& Accuracy$\uparrow$ & QWK$\uparrow$
& Likert$\uparrow$ & ICC \\
\midrule

LIME~\cite{guo2016lime}
& 13.15 & 0.857 & 0.412
& 8.31 & 54.2 & 28.1
& 60.3 & 0.495
& 1.4 & 0.59 \\

MTRL-FIE~\cite{wu2026multi}
& 27.63 & 0.906 & 0.127
& 4.38 & 26.9 & 55.0
& 76.0 & 0.708
& 3.1 & 0.74 \\

DA-CLIP~\cite{luo2024controlling}
& \second{28.02} & \second{0.912} & \second{0.115}
& \second{4.15} & \second{25.6} & \second{57.6}
& \second{78.1} & \second{0.721}
& \second{3.3} & \second{0.75} \\

\textbf{CLARE (Ours)}
& \shortstack{\best{30.48}\best{(+2.46)}}
& \shortstack{\best{0.936}\best{(+0.024)}}
& \shortstack{\best{0.066}\best{($-$0.049)}}
& \shortstack{\best{3.17}\best{($-$0.98)}}
& \shortstack{\best{17.6}\best{($-$8.0)}}
& \shortstack{\best{64.8}\best{(+7.2)}}
& \shortstack{\best{83.5}\best{(+5.4)}}
& \shortstack{\best{0.795}\best{(+0.074)}}
& \shortstack{\best{4.1}\best{(+0.8)}}
& \shortstack{\best{0.82}\best{(+0.07)}} \\

\bottomrule
\end{tabular}}

\end{table*}

\subsection{Qualitative Analysis and Visualization}

Figure~\ref{fig:qualitative} compares CLARE with seven representative baselines, where enlarged regions of interest (red and blue boxes) highlight vessel and lesion recovery. He~et~al. suffers from noticeable haze; Diff-Retinex++ improves brightness but reduces local contrast; fundus-specific methods (I-SECRET, SCR-Net, MTRL-FIE) recover more vessel structures but fail to restore some lesion details; text-guided methods (PromptIR, DA-CLIP) further improve vessel boundaries and recover partial lesion details. CLARE produces results closest to the ground truth, preserving sharper vessels and more complete lesion structures, with the largest improvement observed under challenging degradation conditions.
\begin{figure}[t]
\centering
\includegraphics[width=0.8\linewidth]{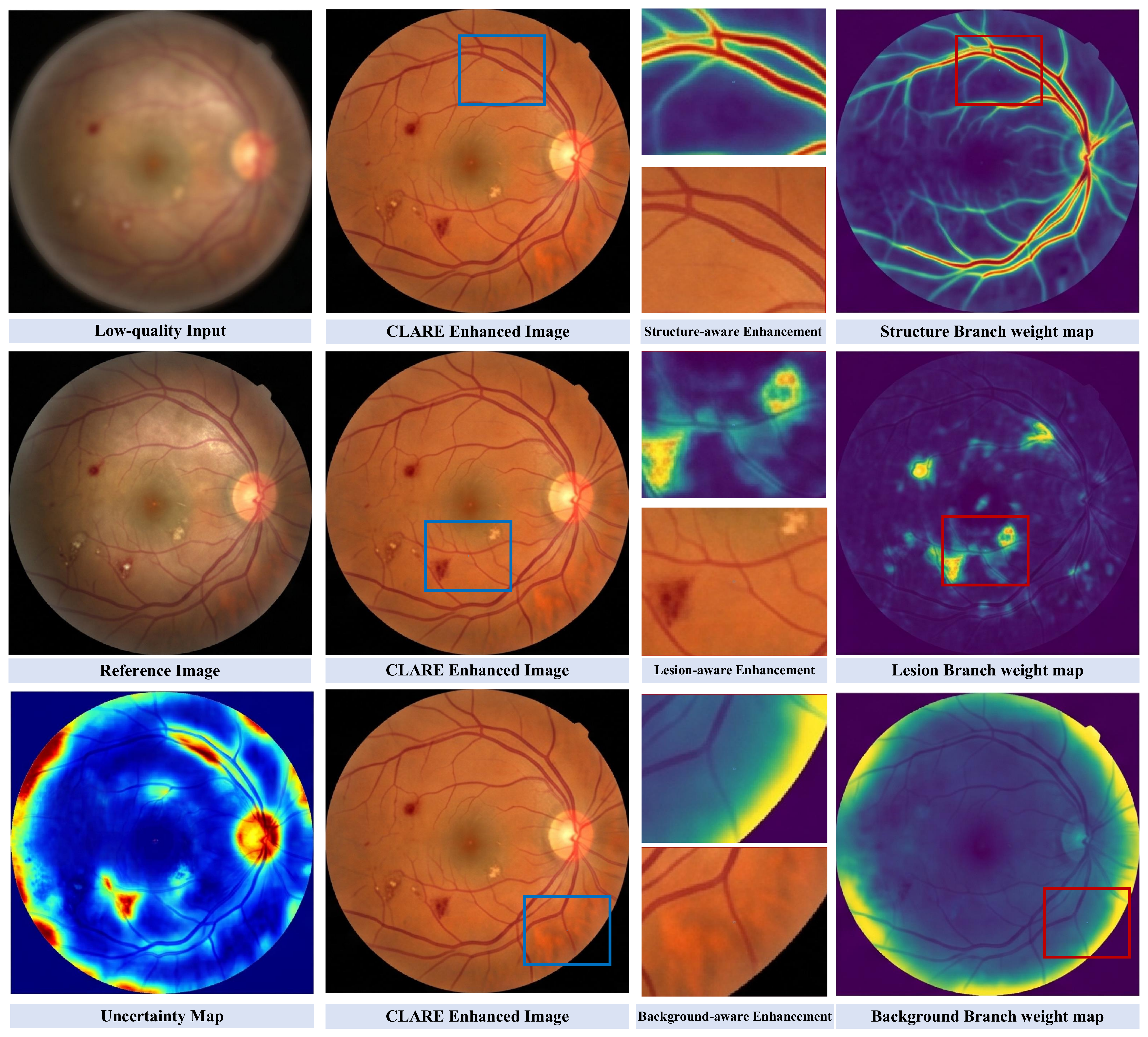}
\caption{Visualization of the clinically guided enhancement process in CLARE.}
\label{fig:res}
\end{figure}
To provide further insight into the performance of CLARE, Figure~\ref{fig:res} visualizes the final enhanced image from the three clinical perspectives together with the corresponding branch attention maps and the uncertainty map. The structure-aware view yields clearer vessel connectivity and sharper anatomical boundaries; the lesion-aware view better preserves subtle pathological details such as hemorrhages and exudates; and the background-aware view improves uneven illumination and low-quality peripheral regions. The branch attention maps show that each branch naturally focuses on its corresponding retinal region, and the uncertainty map responds most strongly near lesion boundaries and severely degraded background regions, where different clinical priors are least consistent, confirming that CLARE learns clinically meaningful region specialization and integrates complementary clinical knowledge into the final enhanced image.

\subsection{Cross-Dataset Zero-Shot Generalization and Downstream Utility}
\label{sec:cross-dataset}
To evaluate cross-dataset generalization, all learning-based methods are trained only on EyeQ-derived synthetic pairs and directly tested on DeepDRiD without fine-tuning. This setting provides a practical domain-shift evaluation while assessing downstream clinical performance. Table~\ref{tab:cross-dataset} reports the strongest representative method from each category. Compared with the in-domain results in Table~\ref{tab:sota-synthetic}, all methods show performance drops under domain shift, but CLARE exhibits the smallest PSNR decrease (0.42 dB), compared with 0.57 dB for MTRL-FIE and 0.53 dB for DA-CLIP. Meanwhile, CLARE maintains a larger PSNR advantage over DA-CLIP (+2.46 dB vs. +2.35 dB in-domain), indicating better generalization to unseen data distributions. This benefit comes from clinical prompt guidance, which provides semantic constraints beyond dataset-specific appearance patterns. Consistently, CLARE improves diagnostic accuracy by 5.4 points over DA-CLIP under zero-shot testing, suggesting that region-aware enhancement better preserves clinically relevant information under domain shift.

\subsection{Ablation Studies}

We evaluate the contributions of the auxiliary losses and architectural components of CLARE on the EyeQ test set. For loss ablation, we remove each auxiliary loss individually while retaining the complete three-branch architecture. For architectural ablation, we remove or replace each component while keeping the full four-loss objective unchanged. Table~\ref{tab:ablation} summarizes the results, with the complete model achieving the best performance across all metrics.

Among the auxiliary losses, removing $\mathcal{L}_{\mathrm{cpc}}$ leads to the largest PSNR decrease of $2.14$~dB, highlighting the importance of encouraging distinct representations for the structure, lesion, and background branches. Removing $\mathcal{L}_{\mathrm{csa}}$ reduces PSNR by $1.51$~dB, supporting the complementary value of prototype-level semantic supervision. Removing $\mathcal{L}_{\mathrm{uhr}}$ decreases PSNR by $1.16$~dB and increases LPIPS from $0.061$ to $0.078$, suggesting that this loss contributes to perceptual quality in visually challenging regions. Removing $\mathcal{L}_{\mathrm{ema}}$ produces the smallest PSNR decrease of $0.74$~dB but still degrades all three metrics, indicating that branch alignment benefits overall enhancement.

For architectural components, replacing region-differentiated prompts with a single holistic prompt causes the largest PSNR decrease of $2.56$~dB, demonstrating the value of region-specific guidance. Removing CPA reduces PSNR by $2.07$~dB, supporting the importance of adapting text embeddings to fundus images. Replacing SPADE with AdaIN and replacing adaptive fusion with fixed-weight fusion decrease PSNR by $1.40$ and $1.27$~dB, respectively, indicating the benefits of spatially adaptive modulation and adaptive integration of complementary branch information. Together, these results show that both the architectural components and auxiliary losses contribute to the performance of CLARE.

\begin{table}[t]
\centering
\caption{Ablation study of auxiliary losses and architectural components on the EyeQ test set. Each variant modifies only the specified loss or component relative to the complete model.}
\label{tab:ablation}
\setlength{\tabcolsep}{5pt}
\resizebox{\linewidth}{!}{%
\begin{tabular}{llccc}
\toprule
Category & Variant & PSNR$\uparrow$ & SSIM$\uparrow$ & LPIPS$\downarrow$ \\
\midrule
Loss
& w/o $\mathcal{L}_{\mathrm{cpc}}$ & 28.76 & 0.905 & 0.094 \\
& w/o $\mathcal{L}_{\mathrm{csa}}$ & 29.39 & 0.913 & 0.082 \\
& w/o $\mathcal{L}_{\mathrm{ema}}$ & 30.16 & 0.927 & 0.073 \\
& w/o $\mathcal{L}_{\mathrm{uhr}}$ & 29.74 & 0.918 & 0.078 \\
\midrule
Architecture
& Holistic prompt instead of region prompts & 28.34 & 0.899 & 0.097 \\
& w/o CPA & 28.83 & 0.907 & 0.092 \\
& AdaIN instead of SPADE & 29.50 & 0.911 & 0.081 \\
& Fixed-weight instead of adaptive fusion & 29.63 & 0.915 & 0.079 \\
\midrule
Full model
& CLARE & \textbf{30.90} & \textbf{0.941} & \textbf{0.061} \\
\bottomrule
\end{tabular}%
}
\end{table}

\subsection{Hyperparameter Sensitivity}
\label{sec:hyperparam}
\begin{figure}[h]
\centering
\includegraphics[width=\linewidth]{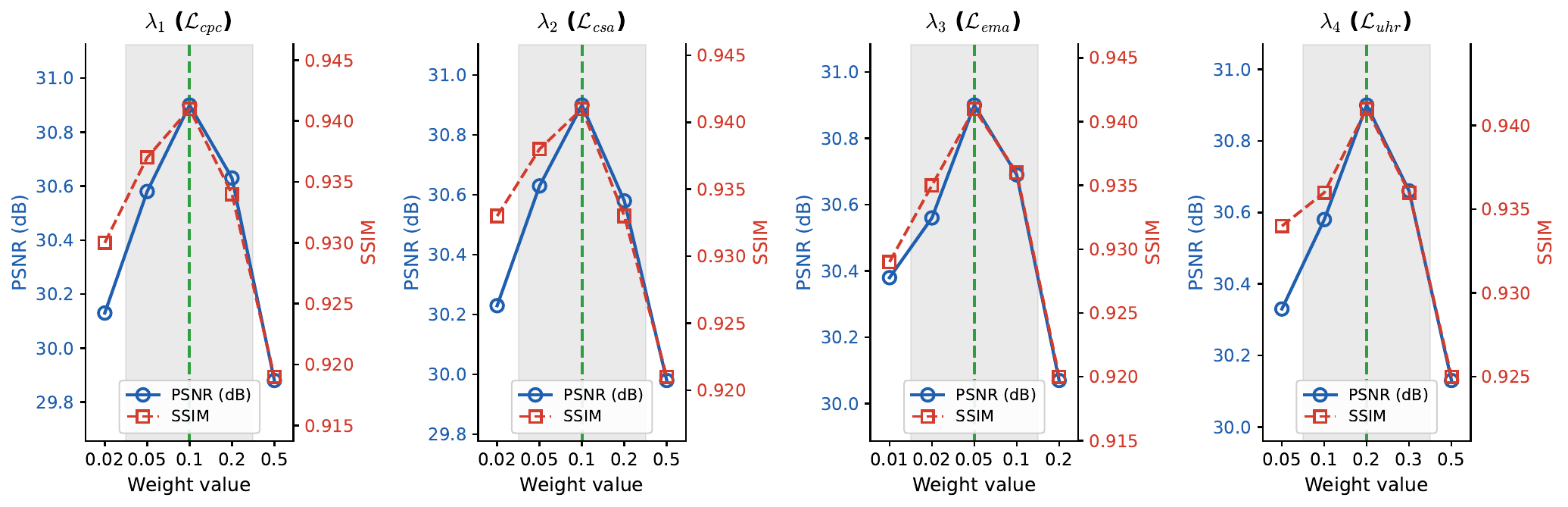}
\caption{Hyperparameter sensitivity analysis on the EyeQ test set. The green dashed line marks the selected value; the grey band indicates the stable region.}
\label{fig:lambda-sweep}
\end{figure}

Beyond confirming the contribution of each loss term, we evaluate the sensitivity of CLARE to the loss weights. Figure~\ref{fig:lambda-sweep} shows the effect of varying each of $\lambda_1,\lambda_2,\lambda_3$, and $\lambda_4$ individually while keeping the others fixed.

All four weights achieve peak performance near their selected values, with less than 1 dB PSNR degradation across the tested range. The contrastive and anchoring weights ($\lambda_1$ and $\lambda_2$) are sensitive to both insufficient and excessive separation of prompt embeddings, while $\lambda_4$ provides stable supervision for hard regions over a relatively broad range. Although $\lambda_3$ shows a similar PSNR trend, larger values risk reducing branch diversity and causing branch collapse, which PSNR alone cannot capture. We therefore choose the more conservative $\lambda_3=0.05$ to maintain branch specialization.

\subsection{Failure Cases}
\begin{figure}[t]
    \centering
    \includegraphics[width=0.8\linewidth]{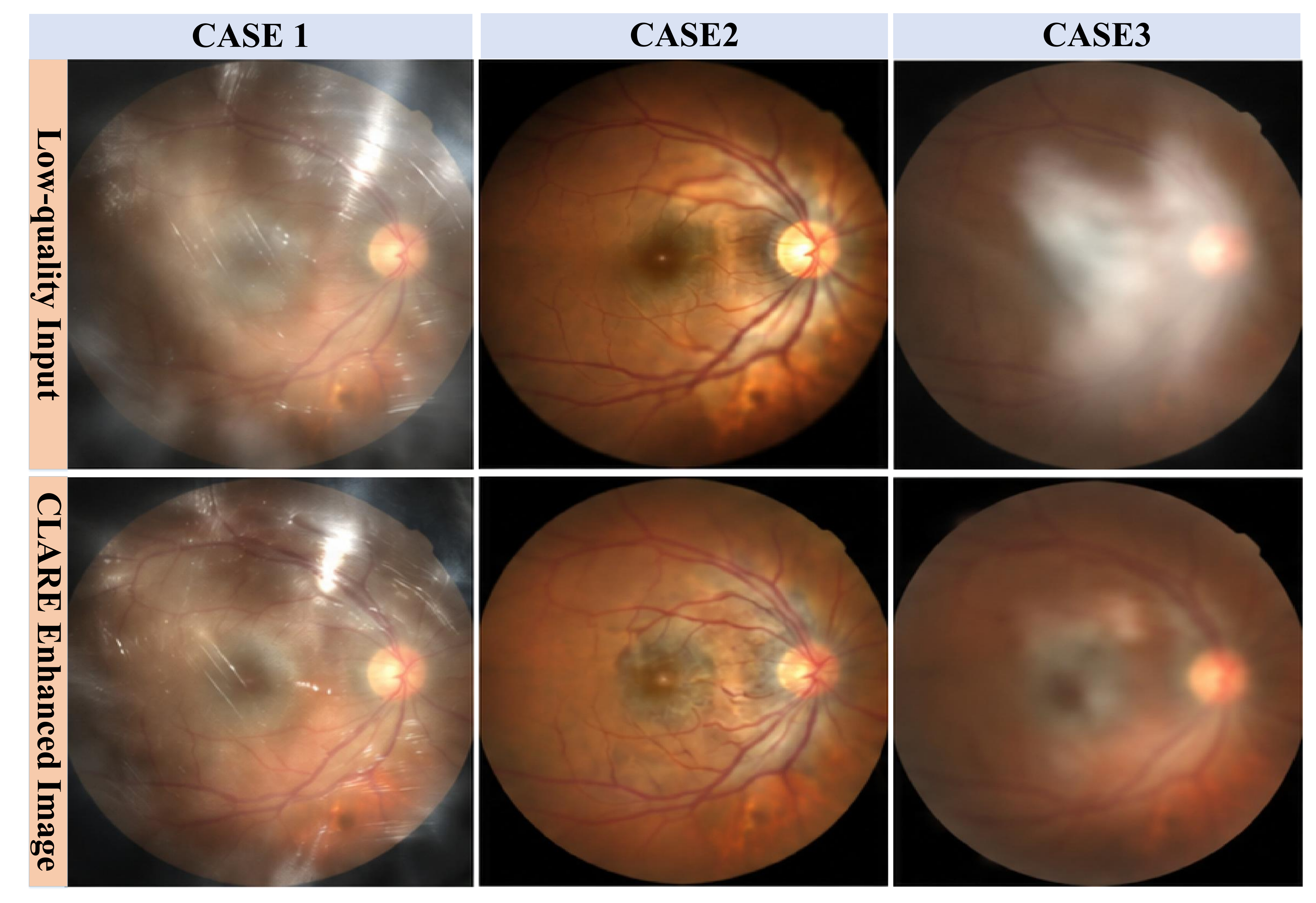}
    \caption{Representative failure cases of CLARE under severe out-of-distribution degradations combining illumination distortion, blur, and artifacts. CLARE improves visibility but struggles to recover severely corrupted retinal structures.}
    \label{fig:fail}
\end{figure}

We further analyze representative failure cases of CLARE under extreme out-of-distribution degradations. As shown in Fig.~\ref{fig:fail}, these examples contain severe compound degradations with combinations of strong illumination distortion, blur, and imaging artifacts beyond the severity observed during training. Although CLARE improves overall visibility and partially restores retinal structures, it still struggles to recover fine details when the original anatomical information is severely corrupted.
Specifically, under heavy artifact contamination (Case 1), the model reduces global degradation effects but cannot completely remove residual imaging artifacts. When degradation overlaps with retinal structures (Case 2), CLARE preserves major vascular patterns while showing limited capability in reconstructing locally corrupted details. In extremely blurred cases (Case 3), the lack of reliable structural cues restricts the effectiveness of region-adaptive enhancement, leading to insufficient texture recovery.
These failures indicate that the limitation mainly arises from the lack of recoverable information under severe unseen degradations rather than from the region-adaptive design itself. Improving robustness against more diverse and extreme degradation distributions remains an important direction for future work.

\section{Conclusion}
This paper presented CLARE, a clinically aware region-adaptive framework for fundus image enhancement. Instead of applying a uniform enhancement strategy to the entire image, CLARE exploits complementary clinical prompts describing retinal structures, pathological lesions, and image degradation to guide region-specific enhancement.
Experiments results on EyeQ and DeepDRiD show that CLARE consistently outperforms existing fundus enhancement methods in image quality, clinical utility, and cross-dataset generalization, indicating that explicit complementary clinical priors offer more effective guidance than conventional global enhancement strategies.
Future work will extend CLARE to other ophthalmic imaging modalities and other medical image enhancement tasks, and integrate richer clinical knowledge from multimodal foundation models to further improve robustness and clinical applicability.

{\small
\bibliographystyle{ieeenat_fullname}
\bibliography{main}
}
\end{document}